%% file: main.tex
\documentclass[10pt,twocolumn,letterpaper]{article}

\usepackage[pagenumbers]{cvpr}
\usepackage{xspace}
\newcommand{\method}{TIDE\xspace}
\newcommand{\E}{\mathbb{E}}
\input{preamble}

\definecolor{cvprblue}{rgb}{0.21,0.49,0.74}
\usepackage[breaklinks,colorlinks,allcolors=cvprblue]{hyperref}

\title{TIDE: Time-Decoupled Iterative On-Policy Distillation for Aesthetics and Realism in Text-to-Image Generation}

\author{%
Yushuai Song\textsuperscript{1,2}, Weining Wang\textsuperscript{1,2}, Weize Quan\textsuperscript{1,2}, Pengbin Yu\textsuperscript{3}, Zhentao Chen\textsuperscript{3},\\
Chengyan Deng\textsuperscript{4}, Jing Liu\textsuperscript{1,2}, Lixin Yan\textsuperscript{3}, Lunxi Yuan\textsuperscript{3}, Dong-ming Yan\textsuperscript{1,2}\\[4pt]
{\small \textsuperscript{1}\,Institute of Automation, Chinese Academy of Sciences}\\
{\small \textsuperscript{2}\,School of Artificial Intelligence, University of Chinese Academy of Sciences}\\
{\small \textsuperscript{3}\,OPPO AI Center, OPPO Inc.}\\
{\small \textsuperscript{4}\,University of Electronic Science and Technology of China}\\
{\small\href{mailto:songyushuai2024@ia.ac.cn}{\texttt{songyushuai2024@ia.ac.cn}}}
}

\makeatletter
\apptocmd{\@maketitle}{%
  \par\noindent
  \begin{minipage}{\textwidth}
    \centering
    \includegraphics[width=\linewidth]{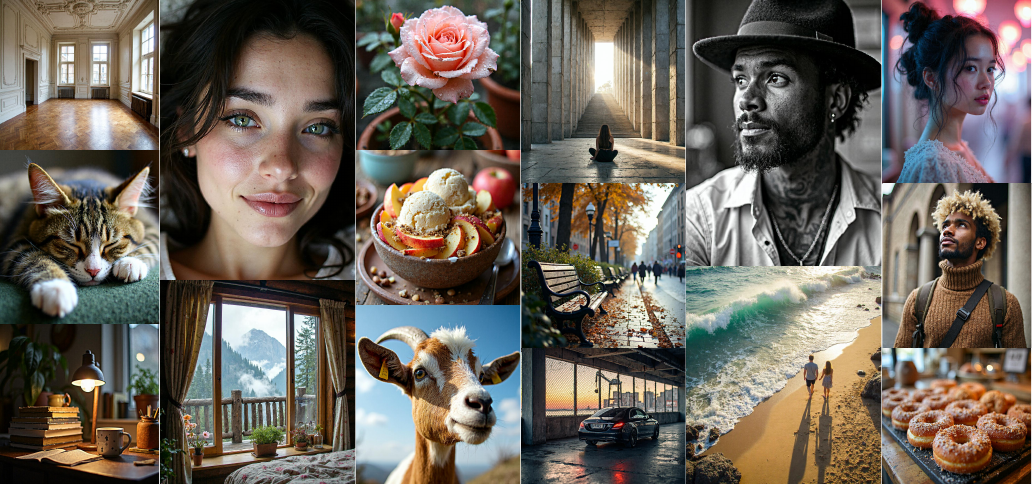}
    \captionof{figure}{
      \textbf{Images generated by FLUX.1-dev fine-tuned with \method.}
      Our method improves both aesthetics and realism over the base model,
      enhancing visual appeal and naturalness while reducing AI artifacts.
    }
    \label{fig:teaser}
  \end{minipage}
  \par\vspace{12pt}
}{}{}
\makeatother

\hypersetup{pdftitle={TIDE: Time-Decoupled Iterative On-Policy Distillation for Aesthetics and Realism in Text-to-Image Generation},pdfauthor={Yushuai Song, Weining Wang, Weize Quan, Pengbin Yu, Zhentao Chen, Chengyan Deng, Jing Liu, Lixin Yan, Lunxi Yuan, Dong-ming Yan}}

\begin{document}
\maketitle
\input{sec/0_abstract}    
\input{sec/1_intro}
\input{sec/2_related_work}

\input{sec/3_Motivation}

\input{sec/4_Method}

\input{sec/5_Experiments}
\input{sec/6_Conclusion}


{
    \small
    \bibliographystyle{ieeenat_fullname}
    \bibliography{main}
}


\end{document}

%% file: preamble.tex
\usepackage{amsthm}

\usepackage{bbm}
\newtheorem{proposition}{Proposition}

\DeclareMathOperator*{\argmin}{arg\,min}

\newcommand{\KL}{D_{\mathrm{KL}}}
\newcommand{\piref}{\pi_{\mathrm{ref}}}
\newcommand{\Aes}{\mathrm{aes}}
\newcommand{\Rea}{\mathrm{real}}

\newtheorem{lemma}{Lemma}

\theoremstyle{remark}



%% file: sec/0_abstract.tex
\begin{abstract}
Text-to-image models should generate images that are both aesthetically pleasing and realistic.
However, optimizing either attribute alone can compromise the other, while jointly optimizing both through reinforcement learning (RL) can introduce gradient conflicts and reward imbalance.
Training separate attribute-specific teachers decouples reward optimization, but integrating their capabilities into a single model remains challenging. Task-based teacher routing does not explicitly enforce both attributes on the same prompts, while fixed-weight distillation often leads to a compromise between them.
In this work, we propose \method, a framework for jointly improving aesthetics and realism in text-to-image flow models.
Motivated by the observation that the two attributes benefit from RL at different denoising stages, TIDE trains aesthetic and realism teachers over staggered timestep windows and integrates them through timestep-scheduled on-policy distillation, emphasizing aesthetic supervision early in denoising and realism supervision later.
To improve capability integration beyond a single distillation round, TIDE alternates between teacher RL and student distillation, initializing both the teachers and the student of each round from the previously distilled student.
Under idealized assumptions, we prove that this iterative procedure improves the combined reward.
Experiments on FLUX.1-dev and FLUX.2-klein demonstrate that \method jointly enhances aesthetic quality and realism, outperforming existing baselines.
The code and model weights will be released upon paper acceptance.
\end{abstract}

%% file: sec/1_intro.tex
\section{Introduction}
\label{sec:intro}

\begin{figure}[t]
  \centering
  \includegraphics[width=\linewidth]{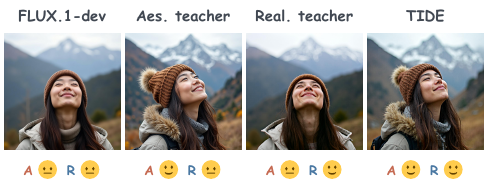}
  \caption{
    \textbf{Joint improvement of aesthetics and realism.}
    Examples from FLUX.1-dev, attribute-specific teachers, and \method.
    Icons provide a qualitative illustration of aesthetics (A) and realism (R).
  }
  \label{fig:attribute_comparison}
\end{figure}

Recent progress in flow matching ~\cite{lipman2022flow,liu2022flow,flux2024} has substantially improved the quality of text-to-image generation.
Reinforcement learning (RL) with learned reward models~\cite{black2024training,fan2023dpok,liu2026flow,xue2025dancegrpo} has become a standard post-training stage for aligning generated images with human preferences. However, it is typically applied to a single objective at a time.
In practice, users expect a single model to satisfy multiple requirements at once. Two of the most important are aesthetics and realism, both of which strongly influence how people judge image quality.
Aesthetics refers to the visual appeal, including  composition, color, and lighting. Realism refers to visual naturalness and the absence of AI artifacts.
Our goal is to  improve both aesthetics and realism jointly in a single model (\cref{fig:attribute_comparison}).

Prior work has optimized these attributes separately. 
Aesthetic or human-preference models  ~\cite{kirstain2023pick,wu2023human,xu2023imagereward}  serve as rewards for aesthetics ~\cite{black2024training,liu2026flow,xue2025dancegrpo}, and synthetic-image detector scores ~\cite{guo2025omniaid,lin2025seeing} serve as rewards for realism ~\cite{ye2026realgen}.
However, improving one attribute often comes at the expense of the other.
Aesthetic reward models tend to favor smooth, oversaturated images with limited detail~\cite{xue2025dancegrpo,shen2025directly}, which gives the outputs a noticeable ``AI look''.  
Conversely, realism rewards push the model toward natural textures but neglect aesthetics, leading to lower aesthetic scores (\cref{tab:main_results}).

A straightforward solution is to optimize both rewards jointly in a single RL run.
However, this approach faces two challenges common to multi-reward alignment~\cite{chen2026mapreduce,lee2025calibrated,li2026diffusionopd,fang2026flow}.
First, gradients from the two objectives can conflict, so improving one reward reduces the other.
Second, differences in optimization difficulty can let the easier objective dominate training and leave the harder one under-optimized.
An alternative is to train attribute-specific experts and then combine them into a single model.
Parameter-merging methods ~\cite{ilharco2022editing,rame2023rewarded,chen2026mapreduce} combine expert weights directly, but their effectiveness depends on how compatible the experts are in parameter space.
On-policy distillation (OPD) ~\cite{agarwal2024policy,gu2024minillm,ma2026mopd} instead trains a student on its own generated trajectories under teacher supervision. 
Recent work has extended OPD to diffusion and flow models~\cite{li2026diffusionopd,fang2026flow}, where task-specific teachers are first trained with RL on respective tasks and then distilled into a single student along the student's own denoising trajectories.

These methods mainly route each training sample to its corresponding teacher. 
For tasks with different input distributions, such as compositional generation, text rendering, and aesthetic optimization, each teacher therefore supervises only the prompts of its own task.
However, matching each teacher on its own task benchmark does not ensure that its capability transfers to other domains  (\cref{fig:opd_comparison}(a)).
Moreover, routing by task is unsuitable for aesthetics and realism. Both are attributes of the same image, so the two teachers must supervise the \emph{same}  prompts, and a single round of OPD learns only a compromise between them (\cref{sec:motivation}).

To address this limitation, we exploit the temporal structure of denoising. Global layout and overall color are largely established at high noise levels, while fine textures are refined at lower noise levels~\cite{choi2022perception,balaji2022ediff}.
Since aesthetics depends largely on composition, color, and lighting, we optimize it mainly at early timesteps.
Realism, in contrast, can be effectively improved at intermediate-to-late timesteps, where textures and details are refined, without relying on the earliest timesteps for optimization. 
We therefore optimize the two attributes over staggered timestep windows, and we show that each teacher’s gains on its target attribute indeed arise mainly from a different denoising stage (\cref{sec:exp_window}).

Building on this observation, we propose \method (Time-Decoupled Iterative On-Policy Distillation) as shown in \cref{fig:pipeline}.
After each attribute teacher is optimized within its own timestep window, we distill both teachers into one student via \emph{timestep-scheduled OPD}. Under this schedule the teacher weights vary with the timestep, favoring the aesthetic teacher at early steps and the realism teacher at later steps.
The student thus follows the more relevant teacher at each denoising stage, rather than learning the same fixed compromise at every step.

Timestep scheduling improves how the teachers are combined, but after a single RL–OPD round the student still falls short of each teacher on that teacher’s target attribute.
We therefore iteratively alternate between RL and OPD, initializing the teachers of each round from the student of the previous round.
Since this student already has part of the teachers’ capabilities, the next teachers require smaller updates and remain closer to the student, which we expect to help the student better inherit both teachers' capabilities.
Under idealized assumptions, we further show that each round improves the combined objective of the two rewards (\cref{sec:method_iter}).

\noindent In summary, our contributions are summarized as follows:
\begin{itemize}
  \item We propose \method, a framework for jointly improving aesthetics and realism in text-to-image generation. It optimizes each attribute teacher within its own timestep window and combines the teachers via timestep-scheduled OPD.
  \item We design an iterative RL-OPD procedure that initializes each round's teachers from the current student, and show that under idealized assumptions each round improves the combined objective of the two rewards.
  \item Experiments on FLUX.1-dev and FLUX.2-klein show that \method improves aesthetics and realism together and outperforms the baselines, with ablations confirming the role of each design.
\end{itemize}

%% file: sec/2_related_work.tex
\section{Related Work}
\label{sec:Related-Work}

\paragraph{RL for Diffusion and Flow Models.}
Early alignment methods optimize rewards with policy-gradient RL~\cite{black2024training,fan2023dpok}, directly optimize differentiable rewards~\cite{clark2024directly}, or learn from preference pairs~\cite{wallace2024diffusion,wang2025unified}.
More recent methods, including Flow-GRPO~\cite{liu2026flow} and DanceGRPO~\cite{xue2025dancegrpo}, adapt group relative policy optimization (GRPO)~\cite{shao2024deepseekmath} to flow-based generation.
DiffusionNFT~\cite{zheng2026diffusionnft} incorporates reward signals into a forward-process flow-matching objective for online RL.
Different noise levels shape different aspects of an image~\cite{choi2022perception,balaji2022ediff}, and prior methods exploit this temporal structure to adapt RL updates across timesteps for better efficiency or credit assignment~\cite{li2026mixgrpo,he2026tempflow}.
In contrast, we assign different timestep ranges to different rewards.
Practical image generation often requires meeting multiple reward objectives simultaneously.
Joint RL optimizes them in a single run, but gradient conflicts can cause trade-offs, while unequal optimization difficulty can let easier objectives dominate and leave harder ones under-optimized~\cite{chen2026mapreduce,lee2025calibrated,li2026diffusionopd,fang2026flow}.

\paragraph{Multi-reward Alignment.}
An alternative is to train reward-specific experts separately and then integrate their capabilities.
Weight-space methods merge fine-tuned model parameters~\cite{wortsman2022model,ilharco2022editing,yadav2023ties}.
Rewarded Soups~\cite{rame2023rewarded} combines reward-specific experts, while MapReduce LoRA~\cite{chen2026mapreduce} alternates expert training and parameter merging to advance the Pareto front.
However, merging depends on compatibility in parameter space, and fixed coefficients limit composition flexibility.
Distribution-space methods instead integrate experts by on-policy distillation (OPD)~\cite{agarwal2024policy,gu2024minillm}, which trains a student on its own samples under dense teacher supervision.
This paradigm has been used to consolidate multiple domain experts in large language models~\cite{xu2026deepseek,xiao2026mimo}, while CoPD~\cite{gu2026co} interleaves domain-specific RL with mutual OPD across expert branches.
DiffusionOPD~\cite{li2026diffusionopd}, Flow-OPD~\cite{fang2026flow}, and DanceOPD~\cite{zhou2026danceopd} extend this paradigm to diffusion and flow models using task-based teacher routing.
However, strong performance on separate task benchmarks does not guarantee that multiple attributes are jointly preserved on the same prompts, and distillation with fixed teacher mixing weights learns a compromise between the teacher distributions.
To mitigate this issue, we adopt an iterative RL--OPD framework that optimizes attribute teachers over different timestep ranges and combines them through timestep-scheduled distillation.

%% file: sec/3_Motivation.tex
\section{Limitations of OPD for Multi-Reward Diffusion Alignment}
\label{sec:motivation}

\begin{figure}[t]
    \centering
    \includegraphics[width=\linewidth]{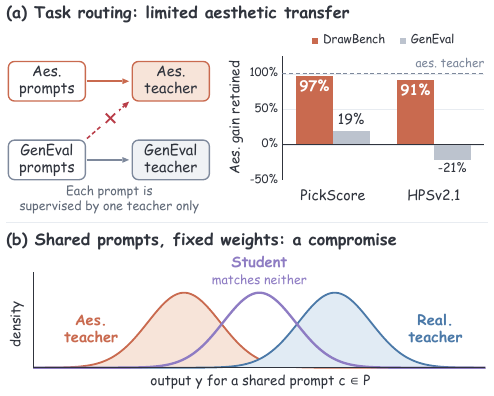}
    \caption{\textbf{Limitations of multi-teacher OPD.}
(a) Aesthetic gain retention of our reproduced
DiffusionOPD~\cite{li2026diffusionopd} student under task routing,
normalized per benchmark and metric
(base model: $0\%$; aesthetic teacher: $100\%$).
(b) An idealized compromise between teacher distributions
under fixed-weight OPD on shared prompts.}
    \label{fig:opd_comparison}
\end{figure}

\subsection{A Unified View of OPD}
\label{sec:mot_setup}

\begin{figure*}[t]
    \centering
    \includegraphics[width=\textwidth]{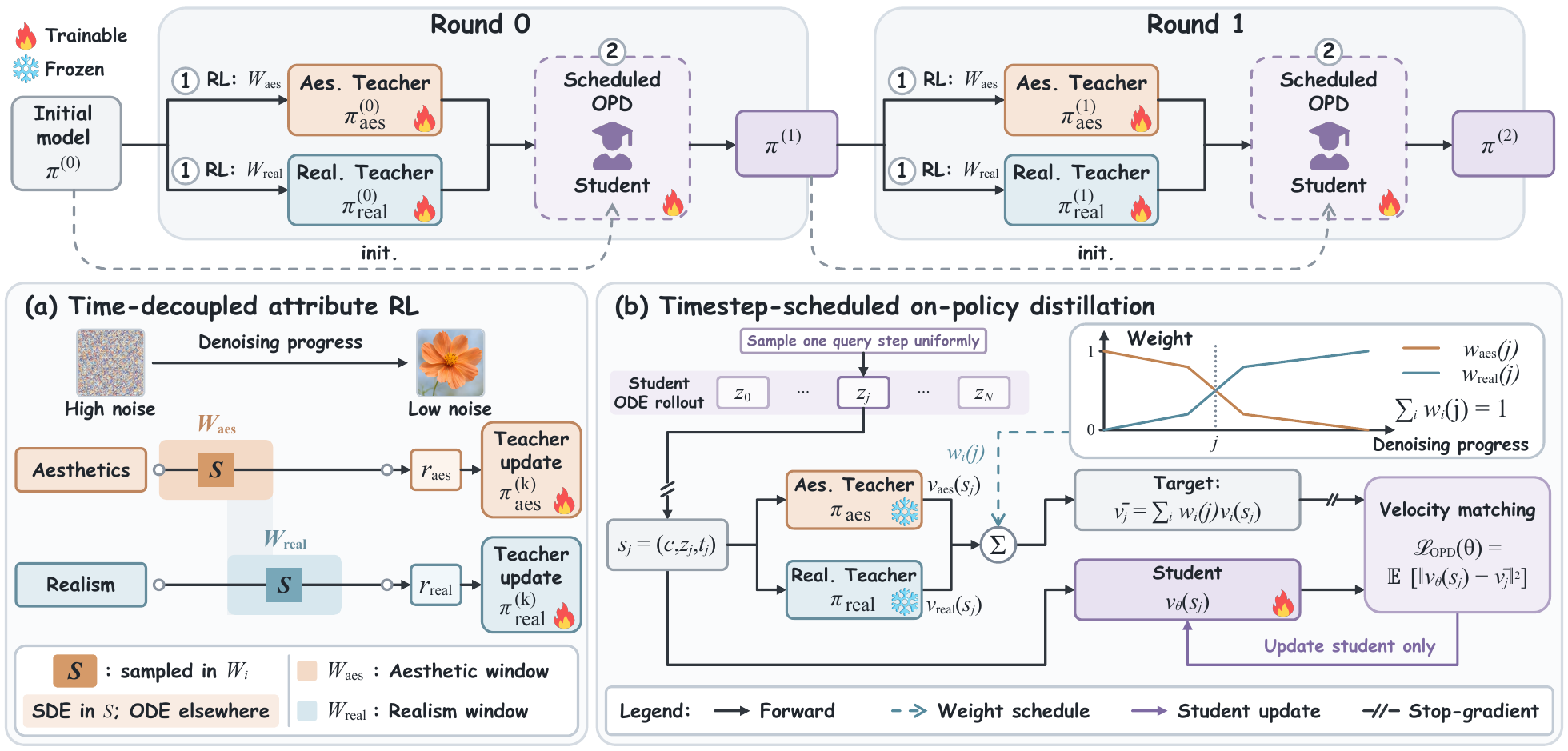}
    \caption{\textbf{Overview of TIDE.} \textbf{Top:} The iterative RL--OPD procedure, with each distilled student initializing the next round. \textbf{(a)} Time-decoupled attribute RL trains aesthetic and realism teachers over staggered timestep windows. \textbf{(b)} Timestep-scheduled OPD distills both teachers into a student, emphasizing aesthetic supervision early and realism supervision later in denoising.}
    \label{fig:pipeline}
\end{figure*}

Let $c$ denote a prompt, $\pi_\theta$ the student, and $N$ the number of generation steps.
We view language and diffusion models as Markov chains over states $s_0,\dots,s_N$~\cite{li2026diffusionopd}, with $s_j=(c,y_{<j})$ for a language model, where $y_{<j}$ are the tokens generated before step $j$, and $s_j=(c,z_j,t_j)$ for a flow model $v_\theta$, where $z_j$ is the noisy latent at time $t_j$.
Multi-teacher OPD~\cite{xiao2026mimo,li2026diffusionopd} matches teachers $\{\pi_i\}$ on student rollouts using weights $w_i\ge0$, $\sum_i w_i=1$, which may depend on the prompt or step:
\begin{equation}
  \mathcal{L}(\theta)=\E_{c}\,\E_{s_{0:N}\sim\pi_\theta}\Big[\sum_{j}\sum_i w_i\,D_j(\theta\,\|\,i)\Big],
  \label{eq:opd_general}
\end{equation}
where $D_j$ is a per-step matching loss.
For language models, $D_j$ is the reverse KL between next-token distributions~\cite{agarwal2024policy,gu2024minillm}.
For flow models, with $v_i$ denoting the velocity field of teacher $i$,
\begin{equation}
  D_j(\theta\,\|\,i)=\gamma_j\,\big\|v_\theta(z_j,t_j,c)-v_i(z_j,t_j,c)\big\|^2,
  \label{eq:kl_velocity}
\end{equation}
where $\gamma_j$ depends on the sampler and loss weighting.
With a suitable $\gamma_j$, this recovers closed-form KL for SDE sampling or $L_2$ matching of one-step ODE transitions~\cite{li2026diffusionopd}.


\subsection{Routing and Shared Supervision}
\label{sec:mot_routing}


In language models, prompts are typically partitioned by domain, such as mathematics and code, into sets $P_i$, each mainly requiring the capability of one teacher~\cite{xu2026deepseek,xiao2026mimo}.
Routing with $w_i(c)=\mathbf{1}[c\in P_i]$ decouples \cref{eq:opd_general} by domain.
With sufficient model capacity, the student can match each teacher's output distribution within its assigned domain.
Existing OPD methods for diffusion models route prompts by task in the same way~\cite{li2026diffusionopd}, but this objective does not directly enforce matching $\pi_i$ on $P_k$ for $k\neq i$, so matching each teacher on its own domain does not guarantee that its capability is fully preserved elsewhere.
In our DiffusionOPD reproduction, the student retains most aesthetic gains on DrawBench~\cite{saharia2022photorealistic} but loses most on GenEval~\cite{ghosh2023geneval}, where the aesthetic teacher provides no distillation supervision (\cref{fig:opd_comparison}(a)).


By contrast, aesthetics and realism are required on every prompt, so both teachers must supervise the same prompt set $P$.
For a fixed $c\in P$, \cref{fig:opd_comparison}(b) illustrates conditional densities over a 1D output coordinate $y$.
We analyze an idealized output-distribution objective with fixed weights $w_{\Aes}+w_{\Rea}=1$, denoting teacher and student distributions by $\pi_i$ and $q$.

\begin{lemma}[Multi-teacher OPD target]
\label{lem:composition}
Let $w_i\ge0$ with $\sum_i w_i=1$.
Then $q^\star:=\argmin_q\sum_i w_i\KL(q\|\pi_i)\propto\prod_i\pi_i^{w_i}$.
If $\pi_i\propto\piref\exp(r_i/\beta)$, the optimum of RL with KL coefficient $\beta$, then $q^\star\propto\piref\exp\!\big(\sum_i w_ir_i/\beta\big)$.
See the \textit{supplementary material} for the proof.
\end{lemma}

\begin{figure*}[t]
  \centering
  \includegraphics[width=\textwidth]{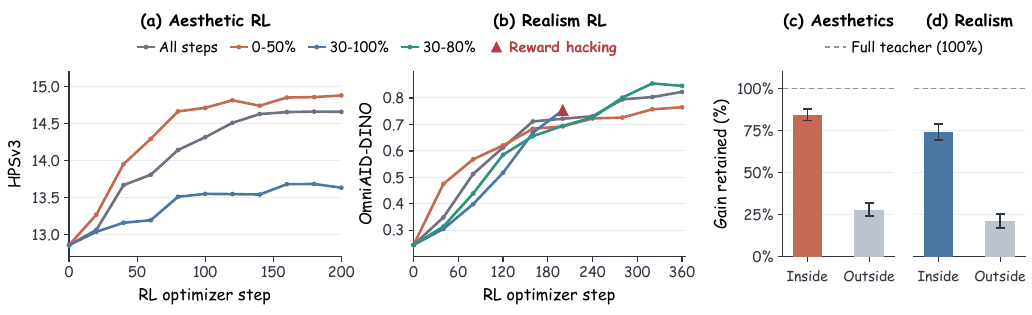}
  \caption{\textbf{Training windows and stage-specific teacher contributions.}
  (a,b) Reward curves under different training windows.
  (c,d) Gains retained when using each teacher only inside or outside the specified interval.
  The red triangle marks training stopped due to reward hacking; error bars show paired-bootstrap $95\%$ confidence intervals.}
  \label{fig:window_stage_analysis}
  \vspace{-2pt}
\end{figure*}

The teachers and the student thus lie in the family $\pi_\lambda\propto\piref\exp\!\big((\lambda_{\Aes}r_{\Aes}+\lambda_{\Rea}r_{\Rea})/\beta\big)$ at $\lambda=(1,0)$, $(0,1)$, and $(w_{\Aes},w_{\Rea})$.

\begin{proposition}[Compromise under fixed weights]
\label{prop:gap}
Let $\lambda(u)=(1-u\,w_{\Rea},\,u\,w_{\Rea})$, $u\in[0,1]$, interpolate from the aesthetic teacher to the student, and let $\mathrm{Cov}_u$ and $\mathrm{Var}_u$ be taken under $\pi_{\lambda(u)}$.
Then

\begin{equation}
\begin{aligned}
&\E_{q^\star}[r_{\Aes}]
-\E_{\pi_{\Aes}}[r_{\Aes}]\\
&\quad=\frac{w_{\Rea}}{\beta}\int_0^1\!\Big(
\underbrace{\mathrm{Cov}_u(r_{\Aes},r_{\Rea})}
_{\text{interaction}}
\underbrace{-\mathrm{Var}_u(r_{\Aes})}
_{\text{dilution}}
\Big)\,du,
\end{aligned}
\label{eq:gap}
\end{equation}
which is negative if $w_{\Rea}>0$ and $\mathrm{Cov}_u<\mathrm{Var}_u$ for all $u\in[0,1]$.
Exchanging $\Aes$ and $\Rea$ gives the corresponding result for $r_{\Rea}$ along the path from the realism teacher to the student.
See the \textit{supplementary material} for the proof.
\end{proposition}

Intuitively, $-\mathrm{Var}_u$ captures supervision dilution from reducing the aesthetic teacher's weight, while $\mathrm{Cov}_u$ captures the cross-attribute interaction from increasing the realism teacher's weight.
Under the stated conditions for both rewards, this interaction cannot offset the dilution loss, and the idealized student falls below each teacher on its respective expected reward.
Together, these terms motivate training attribute-specific teachers over staggered timestep windows (\cref{sec:method_window}) and combining them through timestep-scheduled OPD (\cref{sec:method_opd}).
By emphasizing each teacher at relevant denoising stages, this approach aims to preserve stronger attribute-specific supervision while limiting harmful cross-attribute interference.

%% file: sec/4_Method.tex
\section{Method}
\label{sec:method}

\begin{table*}[t]
\centering
\caption{Quantitative comparison of aesthetics and realism.
The upper block provides the pretrained reference and attribute-specific teachers,
while the lower block presents the main comparison methods.
Higher is better for all metrics.
Within the lower block, the best and second-best results are bold and underlined, respectively.
Metrics marked with $\dagger$ are not used as rewards during RL training.}
\label{tab:main_results}
\small
\setlength{\tabcolsep}{4pt}
\renewcommand{\arraystretch}{1.1}
\resizebox{\textwidth}{!}{
\begin{tabular}{lcccccccc}
\toprule
& \multicolumn{4}{c}{Aesthetics} & \multicolumn{4}{c}{Realism} \\
\cmidrule(lr){2-5}\cmidrule(lr){6-9}
Method & PickScore $\uparrow$ & HPSv3 $\uparrow$ & HPSv2.1$^{\dagger}$ $\uparrow$ & Aesthetic$^{\dagger}$ $\uparrow$ & OmniAID $\uparrow$ & OmniAID-DINO $\uparrow$ & FakeVLM$^{\dagger}$ $\uparrow$ & Forensic-Chat$^{\dagger}$ $\uparrow$ \\
\midrule
FLUX.1-dev & 23.14 & 13.24 & 0.310 & 6.14 & 0.095 & 0.227 & 0.080 & 0.339 \\
Aesthetic teacher (0--50\%) & 24.05 & 15.03 & 0.338 & 6.54 & 0.146 & 0.229 & 0.164 & 0.280 \\
Realism teacher (0--50\%) & 22.75 & 13.56 & 0.296 & 5.93 & 0.705 & 0.802 & 0.444 & 0.677 \\
Realism teacher (30--80\%) & 22.83 & 13.25 & 0.297 & 5.92 & 0.730 & 0.887 & 0.542 & 0.700 \\
\midrule
FLUX.1-Kontext-dev & 22.32 & 11.62 & 0.294 & 5.94 & 0.104 & 0.198 & 0.100 & 0.392 \\
FLUX.1-Krea-dev & 23.31 & 12.49 & 0.306 & 6.00 & 0.326 & 0.528 & 0.343 & 0.530 \\
SRPO & 23.13 & 12.66 & 0.296 & 5.96 & 0.173 & 0.571 & 0.225 & \textbf{0.606} \\
Joint RL (shared) & 23.49 & 14.49 & 0.321 & 6.27 & 0.382 & 0.551 & 0.286 & 0.462 \\
Joint RL (staggered) & \textbf{23.71} & \textbf{14.80} & \textbf{0.330} & \textbf{6.35} & 0.320 & 0.564 & 0.212 & 0.379 \\
Equal-weight OPD & 23.56 & 14.62 & 0.321 & 6.25 & 0.388 & 0.562 & 0.296 & 0.473 \\
MapReduce LoRA ($K=2$) & 23.59 & 14.68 & 0.323 & 6.26 & \underline{0.583} & \underline{0.622} & \underline{0.419} & 0.501 \\
\textbf{TIDE ($K=2$)} & \underline{23.67} & \underline{14.77} & \underline{0.325} & \underline{6.31} & \textbf{0.710} & \textbf{0.896} & \textbf{0.552} & \underline{0.576} \\
\bottomrule
\end{tabular}
}
\end{table*}


\subsection{Time-decoupled Attribute RL}
\label{sec:method_window}

We choose the attribute-specific training windows based on the temporal structure of denoising: global layout and overall color mainly develop at earlier, high-noise steps, while fine textures are refined at later, low-noise steps~\cite{choi2022perception,balaji2022ediff}.
Since aesthetics depends largely on composition and color, we expect aesthetic RL to benefit more from updates at earlier steps.
Realism, in contrast, may be effectively improved at intermediate-to-late steps as textures and details develop, without directly optimizing the earliest steps.
We therefore train the two attribute teachers over staggered timestep windows. Our window ablations and stage-specific evaluations support this design (\cref{sec:exp_window}), motivating timestep-scheduled OPD (\cref{sec:method_opd}).

Both attribute teachers are initialized from a shared model $\piref$, whose frozen copy serves as the regularization reference.
We combine GRPO-Guard updates~\cite{wang2026grpo} with mixed ODE--SDE sampling following Flow-GRPO-Fast~\cite{liu2026flow,li2026mixgrpo}.
For teacher $i$, we uniformly sample a short consecutive block $S$ within its assigned window $W_i$, using SDE sampling inside $S$ and ODE sampling elsewhere.
Group-normalized attribute rewards provide the advantages for the window-restricted objective:
\begin{equation}
  \mathcal{L}_{i,\mathrm{RL}}
  =
  \E\left[
  \frac{1}{|S|}\sum_{j\in S}
  \left(
  \ell_{i,j}^{\mathrm{Guard}}
  +\beta D_{\mathrm{KL},j}(\pi_i\|\piref)
  \right)
  \right],
  \label{eq:window_rl}
\end{equation}
where $\ell_{i,j}^{\mathrm{Guard}}$ is the group-averaged policy loss,
the KL term is evaluated at the sampled state at step $j$,
and $\beta$ controls the regularization strength.

\subsection{Timestep-scheduled OPD}
\label{sec:method_opd}

The dilution and interaction terms under fixed-weight distillation (\cref{eq:gap}) motivate timestep-dependent teacher weights guided by the training windows (\cref{sec:method_window}).
This aims to preserve stronger attribute-specific supervision at relevant denoising stages while limiting harmful cross-attribute interference.

We distill the two frozen teachers into a student initialized from $\piref$.
For each prompt, the student generates an ODE trajectory.
To reduce training cost, we adopt the single-query strategy of DanceOPD~\cite{zhou2026danceopd}, supervising the student at one state per trajectory.
We uniformly sample the query step $j$ along the trajectory to cover stages relevant to both teachers and query both at $s_j=(c,z_j,t_j)$.
Writing $v_i(s_j)$ for teacher $i$'s velocity prediction, the target and training objective are
\begin{equation}
\begin{gathered}
  \bar v_j
  =w_{\Aes}(j)v_{\Aes}(s_j)
  +w_{\Rea}(j)v_{\Rea}(s_j),\\[2pt]
  \mathcal{L}_{\mathrm{OPD}}(\theta)
  =\E\left[\left\|v_\theta(s_j)-\bar v_j\right\|^2\right],
\end{gathered}
\label{eq:scheduled_opd}
\end{equation}
where $w_i(j)\ge0$ and $\sum_i w_i(j)=1$.
Rollout states and teacher predictions are detached during optimization.


We use a monotone piecewise-linear schedule over sampling progress
(\cref{sec:exp_window}),
favoring the aesthetic teacher early and the realism teacher later.
This yields a stage-dependent combination that emphasizes each teacher
where it contributes more to its target attribute, rather than using
fixed teacher weights throughout denoising.

\subsection{Iterative RL--OPD}
\label{sec:method_iter}
Timestep-scheduled OPD improves teacher combination, but the student after a single round still falls short of each teacher on its respective attribute.
We therefore use the distilled student to initialize the next round.
Since it already inherits part of the teachers' capabilities, later teachers require smaller updates and remain closer to it, which we expect to help subsequent students better inherit both capabilities.
To analyze how iteration affects the combined reward, let $\pi^{(k)}$ denote the student after $k$ rounds, with $\pi^{(0)}$ the pretrained model.
We consider an idealized output-distribution setting with fixed teacher weights and $\pi^{(k)}$ as the shared reference in round $k$.
\begin{proposition}[Idealized improvement]
\label{prop:iter_improvement}
Let $\bar r=\textstyle\sum_i w_i r_i$ be a bounded combined reward,
with $w_i\ge0$ and $\textstyle\sum_i w_i=1$.
If $\bar r$ is not almost surely constant under $\pi^{(k)}$,
then under the idealized setting of \cref{lem:composition},
each exact RL--OPD iteration satisfies
(proof in the \textit{supplementary material}):
\begin{equation}
  \E_{\pi^{(k+1)}}[\bar r]
  >
  \E_{\pi^{(k)}}[\bar r].
  \label{eq:iter_improvement}
\end{equation}
\end{proposition}
In practice, both attribute teachers and the next student are initialized from $\pi^{(k)}$, whose frozen copy serves as the reference for teacher training.
We alternate the following RL and OPD updates for $K$ rounds and use the final student $\pi^{(K)}$ for generation:
\begin{equation}
\begin{aligned}
  \pi_i^{(k)}
  &\leftarrow
  \mathrm{RL}_{W_i}\big(\pi^{(k)};r_i\big),\\
  \pi^{(k+1)}
  &\leftarrow
  \mathrm{OPD}_{w(\cdot)}
  \big(\pi^{(k)};\pi_{\Aes}^{(k)},\pi_{\Rea}^{(k)}\big),
\end{aligned}
  \label{eq:iteration}
\end{equation}
where $\mathrm{RL}_{W_i}$ denotes RL within window $W_i$,
and $\mathrm{OPD}_{w(\cdot)}$ denotes OPD with teacher-weight
schedules $w_i(j)$.
While \cref{prop:iter_improvement} concerns idealized fixed-weight
distillation, the results in \cref{tab:iteration_rounds} also
demonstrate the benefits of iteration with timestep-scheduled OPD.
\par

%% file: sec/5_Experiments.tex
\section{Experiments}
\label{sec:experiments}

\begin{figure*}[t]
    \centering
    \includegraphics[width=\textwidth]{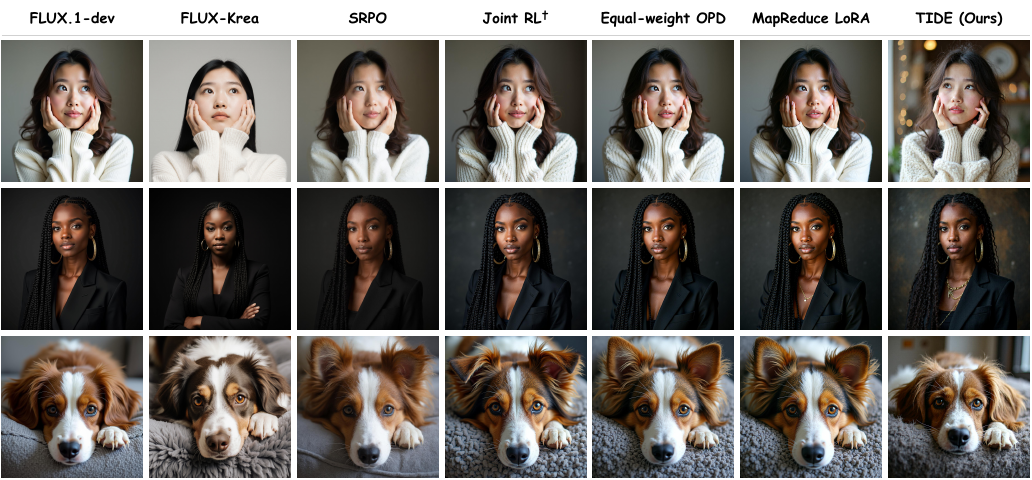}
    \caption{
    \textbf{Qualitative comparison of different methods.}
    Joint RL$^{\dagger}$ uses training windows of $0$--$50\%$ for aesthetics
    and $30$--$80\%$ for realism.
    Equal-weight OPD uses $K=1$; MapReduce LoRA and TIDE use $K=2$.
    }
    \label{fig:qualitative_realgen_comparison}
    \vspace{-2pt}
\end{figure*}

\subsection{Experimental Setup}
\label{sec:exp_setup}

\paragraph{Training Setup.}
Our main experiments use FLUX.1-dev~\cite{flux2024}.
Teacher RL combines Flow-GRPO-Fast~\cite{liu2026flow} and GRPO-Guard~\cite{wang2026grpo}.
For realism, we follow the RealGen v2 implementation~\cite{ye2026realgen}, using OmniAID and OmniAID-DINO~\cite{guo2025omniaid} alongside LongCLIP~\cite{zhang2024long} rewards.
We omit VisualQuality~\cite{wu2026visualquality} to avoid excessive texture sharpening and smoothing.
For aesthetics, we use HPSv3~\cite{ma2025hpsv3} and PickScore~\cite{kirstain2023pick} rewards.
For \method, we train the aesthetic and realism teachers over $0$--$50\%$ and $30$--$80\%$ of the denoising steps, respectively, and use $K=2$ RL--OPD rounds by default.
Window ablations are reported in \cref{sec:exp_window}.
Training data, further implementation details, and results on FLUX.2~\cite{blackforestlabs2026flux2klein} are provided in the \textit{supplementary material}.

\paragraph{Evaluation Protocol.}
We use HPDv2 test prompts from DiffusionDB and COCO captions~\cite{wu2023human}, and RealBench prompts derived from real-world photographs~\cite{ye2026realgen}.
We randomly hold out 50 prompts from each source for validation, leaving 350 and 991 test prompts, respectively.
We evaluate aesthetics and realism on both sets to assess whether joint improvements hold across prompt sources.
For aesthetics, we report PickScore~\cite{kirstain2023pick}, HPSv3~\cite{ma2025hpsv3}, HPSv2.1~\cite{wu2023human}, and Aesthetic~\cite{schuhmann2022laionaesthetics} to assess the visual appeal of generated images.
For realism, we use synthetic-image detectors OmniAID and OmniAID-DINO~\cite{guo2025omniaid}, FakeVLM~\cite{wen2026spot}, and Forensic-Chat~\cite{lin2025seeing} as proxies for visual naturalness and the absence of AI artifacts.
The last two metrics in each group are not used as RL rewards and help assess whether \method's gains stem solely from reward hacking.
\Cref{tab:main_results} reports the equally weighted average of the two test-set means for each metric.

\paragraph{Baselines.}
We compare \method with four groups of baselines:
(1) \emph{FLUX.1-based models}, including the base FLUX.1-dev, the image-editing model FLUX.1-Kontext~\cite{labs2025flux}, and models optimized for human preferences or realism (FLUX-Krea~\cite{fluxkrea2025} and SRPO~\cite{shen2025directly});
(2) \emph{Single-attribute teachers}, including an aesthetic teacher trained over $0$--$50\%$ and realism teachers with $0$--$50\%$ and $30$--$80\%$ training windows;
(3) \emph{Joint RL}, which alternates between aesthetic and realism updates in a single model, using the same per-attribute prompt sets and corresponding rewards as in single-attribute RL, with either a shared training window or \method's attribute-specific windows;
and (4) \emph{Expert combination}, including MapReduce LoRA~\cite{chen2026mapreduce}, which merges expert parameters over $K=2$ rounds, and single-round OPD with equal teacher weights.
Unless otherwise specified, RL uses Flow-GRPO-Fast's default training window covering $0$--$50\%$ of the denoising steps.
All methods with separately trained attribute teachers follow a common checkpoint-selection protocol.
First-round teachers are trained until their validation scores converge, using OmniAID for realism and PickScore for aesthetics.
To limit over-optimization, we select later-round checkpoints whose scores are closest to those of the corresponding first-round teachers; if training converges below the target score, we use the converged checkpoint.

\subsection{Timestep Windows and Teacher Scheduling}
\label{sec:exp_window}

We study first-round teachers initialized from the same FLUX.1-dev reference, using the 100 validation prompts in \cref{sec:exp_setup}.
All timestep ranges refer to sampling progress from high to low noise.

\paragraph{Training-window selection.}
We compare full-range training, $0$--$50\%$, and $30$--$100\%$ for both attributes, additionally testing $30$--$80\%$ for realism.
For aesthetics, the $0$--$50\%$ window achieves the highest final HPSv3 score.
For realism, $30$--$80\%$ training yields a higher final OmniAID-DINO score than full-range and $0$--$50\%$ training, showing that effective gains are possible without directly optimizing the earliest steps (\cref{fig:window_stage_analysis}(a,b)).
The $30$--$100\%$ realism run is stopped at step 200 due to reward hacking.
This primarily manifests as low-level visual degradation; full-range training exhibits similar but milder degradation.
We hypothesize that optimization at the final denoising steps is more susceptible to reward hacking when updates are concentrated on intermediate-to-late stages.
We therefore select $0$--$50\%$ for aesthetics and $30$--$80\%$ for realism.
The \textit{supplementary material} provides PickScore and OmniAID curves showing similar trends, along with qualitative examples of reward hacking.

\paragraph{Stage-specific teacher contributions.}
Window-restricted RL may also change predictions outside the training window.
We compare using each selected teacher only inside or outside its analysis interval, with the reference elsewhere: $0$--$50\%$ for aesthetics and $30$--$100\%$ for realism.
All settings use ODE sampling with identical prompts and initial noise.
We normalize each metric's gain over the reference by the gain from using the same teacher throughout denoising, then average the resulting ratios across HPSv3 and PickScore for aesthetics, and OmniAID and OmniAID-DINO for realism.
Inside-only use retains substantially more gain than outside-only use (\cref{fig:window_stage_analysis}(c,d)), indicating that, under the selected training windows, the aesthetic teacher's gains arise mainly from early sampling steps, whereas the realism teacher's gains arise mainly from intermediate-to-late steps.

\begin{table}[t]
  \centering
  \caption{\textbf{Teacher windows and expert combination ($K=1$).}
R window denotes the realism teacher's training interval.
PS and OA-DINO denote PickScore and OmniAID-DINO, respectively.
Metrics marked with $\dagger$ are not used as RL rewards.
Higher is better for all metrics, with the best results shown in bold.}
  \label{tab:teacher_windows_combination_k1}

  \begingroup
  \small
  \setlength{\tabcolsep}{1.5pt}
  \renewcommand{\arraystretch}{1.1}
  \begin{tabular*}{\columnwidth}{@{\extracolsep{\fill}}lccccc@{}}
    \toprule
    \multicolumn{2}{c}{}
      & \multicolumn{2}{c}{Aesthetics}
      & \multicolumn{2}{c}{Realism} \\
    \cmidrule(lr){3-4}\cmidrule(lr){5-6}
    Method & R window & PS & HPSv2.1$^{\dagger}$
      & OA-DINO & FakeVLM$^{\dagger}$ \\
    \midrule
    LoRA merge & $0$--$50\%$
      & 23.55 & 0.321 & 0.566 & 0.302 \\
    Equal OPD & $0$--$50\%$
      & 23.56 & 0.321 & 0.562 & 0.296 \\
    \midrule
    LoRA merge & $30$--$80\%$
      & 23.60 & 0.321 & 0.655 & 0.322 \\
    Equal OPD & $30$--$80\%$
      & 23.61 & 0.320 & 0.661 & 0.346 \\
    Hard OPD & $30$--$80\%$
      & 23.54 & 0.321 & \textbf{0.822} & \textbf{0.460} \\
    \midrule
    \textbf{TIDE} & $30$--$80\%$
      & \textbf{23.66} & \textbf{0.323} & 0.801 & 0.454 \\
    \bottomrule
  \end{tabular*}
  \endgroup
  \vspace{-2pt}
\end{table}

\paragraph{Teacher-weight scheduling.}
Based on these stage-specific contributions, we use a monotone piecewise-linear schedule that favors aesthetic supervision early and realism supervision later.
Let $p=\frac{j}{N-1}$ denote normalized sampling progress.
The realism-teacher weight is linearly interpolated through the $(p,w_{\Rea})$ pairs
$(0,0)$, $(0.3,0.2)$, $(0.5,0.8)$, and $(1,1)$,
with $w_{\Aes}=1-w_{\Rea}$.
We examine the effects of different teacher-weight schedules in our ablation study.

\subsection{Main Results}
\label{sec:main_results}

\Cref{tab:main_results} shows that \method jointly improves aesthetics
and realism, achieving stronger overall performance than the main
comparison methods.
The single-attribute teachers exhibit clear specialization:
strong performance on their target attribute does not consistently
translate into improvements on the other attribute.

For Joint RL, we consider two settings: a shared default training window
of $0$--$50\%$ for both attributes, and staggered windows matching
\method's time-decoupled attribute RL, with $0$--$50\%$ for aesthetics
and $30$--$80\%$ for realism.
The staggered setting improves aesthetic performance.
However, \method achieves substantially higher realism scores while
maintaining comparable aesthetic performance.
These results suggest that assigning different timestep windows alone
is insufficient to achieve a comparable balance between the two
attributes through joint optimization.

\method ($K=2$) outperforms single-round equal-weight OPD and MapReduce LoRA~\cite{chen2026mapreduce} ($K=2$) across all reported metrics.
Although MapReduce LoRA requires no additional training during expert
merging, \method's OPD stage takes only a small fraction of the time
spent training the teachers, introducing limited additional training
overhead (see \textit{supplementary material}).
Qualitative comparisons in \cref{fig:qualitative_realgen_comparison} further illustrate these improvements.
The \textit{supplementary material} provides additional experiments,
including a user study assessing whether these metric gains align
with human judgments of aesthetics and realism.

\begin{table}[t]
  \centering
  \caption{\textbf{Effect of iterative RL--OPD.}
  Metrics marked with $\dagger$ are not used as RL rewards.
  Higher is better for all metrics, with the best results shown in bold.}
  \label{tab:iteration_rounds}

  \begingroup
  \small
  \setlength{\tabcolsep}{2.5pt}
  \renewcommand{\arraystretch}{1.1}
  \begin{tabular*}{\columnwidth}{@{\extracolsep{\fill}}ccccc@{}}
    \toprule
      & \multicolumn{2}{c}{Aesthetics}
      & \multicolumn{2}{c}{Realism} \\
    \cmidrule(lr){2-3}\cmidrule(lr){4-5}
    Rounds $K$ & PickScore & HPSv2.1$^{\dagger}$
      & OmniAID-DINO & FakeVLM$^{\dagger}$ \\
    \midrule
    1 & 23.66 & 0.323 & 0.801 & 0.454 \\
    2 & 23.67 & 0.325 & 0.896 & \textbf{0.552} \\
    3 & \textbf{23.71} & \textbf{0.327}
      & \textbf{0.900} & 0.535 \\
    \bottomrule
  \end{tabular*}
  \endgroup
  \vspace{-5pt}
\end{table}

\subsection{Ablation Studies}
\paragraph{Teacher windows and expert combination.}
We fix the aesthetic teacher's RL window to the default $0$--$50\%$
and compare realism windows of $0$--$50\%$ and $30$--$80\%$ under
different expert combination rules
(\cref{tab:teacher_windows_combination_k1}).
Hard OPD switches from aesthetic to realism supervision at $40\%$
denoising progress, while \method uses a piecewise-linear
teacher-weight schedule.
With staggered teacher windows, both methods emphasize aesthetic
supervision early and realism supervision later, achieving substantially
higher realism scores than LoRA merging and equal-weight OPD.
These results support emphasizing each teacher at the denoising stages
where it contributes more to its target attribute. We adopt the piecewise-linear schedule to provide a gradual transition between the two teachers.

\paragraph{Number of iterations.}
Increasing $K$ from $1$ to $2$ substantially improves realism scores
(\cref{tab:iteration_rounds}).
The second round requires only about a quarter of the training time
of the first round (see the \textit{supplementary material}).
Further increasing $K$ to $3$ yields limited additional benefits.
We therefore use $K=2$ in our main experiments to balance
performance and training cost.

%% file: sec/6_Conclusion.tex
\section{Conclusion}
\label{sec:conclusion}

We presented \method, a framework for jointly improving aesthetics
and realism in text-to-image flow models.
It trains attribute-specific teachers over staggered timestep
windows and combines them through timestep-scheduled OPD,
emphasizing aesthetic supervision early and realism supervision
later in denoising.
Iterative RL--OPD uses each distilled student to initialize the next round's teachers and student, further improving capability integration.
Experiments demonstrate that \method achieves a better balance
between aesthetics and realism than the baselines. 
Ablations support the benefits of timestep-dependent teacher composition and iteration.